\documentclass[runningheads]{llncs}

\usepackage[T1]{fontenc}
\usepackage{newtxtext}
\usepackage[varvw]{newtxmath}
\usepackage{graphicx}
\usepackage{gensymb}
\usepackage{booktabs}
\usepackage{rotating}
\usepackage{pifont}
\usepackage{amsmath}
\usepackage{enumitem}
\newcommand{\yes}{\ding{51}}
\newcommand{\no}{\ding{55}}
\usepackage{hyperref}

\begin{document}

\title{UnaWear: 3D Adversarial Clothes for Evading Aerial Person Detection}

\author{Jude Ramanan
\and Noah Apthorpe
}
\institute{Colgate University, Hamilton NY 13346, USA
\\
\email{\{jramanan,napthorpe\}@colgate.edu}}

\maketitle

\begin{abstract}
Patch attacks, physical printed patterns with the ability to evade computer vision systems, have received growing attention in recent years. Existing patch attacks against person detection systems have assumed horizontal camera angles, while attacks targeting overhead cameras have struggled to simultaneously account for varying viewing angles, distances, and physical conditions. We therefore present UnaWear, a pipeline for producing adversarial clothing that evades aerial person detection systems. UnaWear combines differentiable 3D rendering, a novel frequency-bottleneck augmentation, a physical printing process, and considerations for slicing-aided inference. Our core contribution is a new approach to generating training samples that involves rendering candidate textures onto clothing in real aerial footage, matched to each frame's recorded viewpoint. This allows us to preserve natural factors such as blur, illumination, and subject position. Testing on held-out frames shows effectiveness at distances up to 18 meters (the point at which person detection fails), with elevations between 50 and 90 degrees, and all 360 degrees of azimuth. Furthermore, we show that ensemble training allows for transferability to unknown and more advanced models while outperforming whitebox training optimized against a specific model. Finally, we argue for using pixels, rather than naive distances, as a primary metric of success for patch attacks in future work to allow for cleaner comparisons within the literature. 

\end{abstract}

\section{Introduction}

As artificial intelligence (AI) becomes more and more integrated in society, there is a growing need for research on the privacy and robustness of deployed systems. Computer vision (CV) systems for person detection are an important example, as person detection has been increasingly deployed in a wide variety of applications, including search and rescue~\cite{sambolek2021automatic} and law enforcement~\cite{nguyen2025person}. 
Like other deep learning models, person detectors are vulnerable to adversarial machine learning (AML) and can be misled by carefully crafted inputs.
Physical adversarial patches, printed patterns that deceive computer vision systems, have received particular attention in recent years~\cite{brown2017adversarial,thys2019fooling,xu2020adversarial}. Because they require only a printer to physically produce, patches offer individuals a low-cost way to avoid automated detection and an effective way for researchers to test detector robustness.

Patch attacks~\cite{brown2017adversarial} began as simple printed patterns that compromised classifier outputs, but quickly expanded to person detection~\cite{thys2019fooling}, and most recently, clothing~\cite{xu2020adversarial}. In particular, recent work has looked at improving robustness to different viewing angles~\cite{hu2022adversarial}, incorporating physical considerations~\cite{hu2023physically}, and succeeding at range~\cite{cheng2024full,zhu2026rfa}. Most of this work, however, assumes a camera at ground level viewing people head-on. Aerial cameras, such as those mounted on drones, introduce several new obstacles. Patches must remain effective across variations in elevation (as opposed to just azimuth), and less of the subject is visible as the camera moves directly overhead. Patches also occupy fewer pixels as distance and altitude increase. The ground fills more of the background in outdoor aerial footage, increasing the impact of grass, sand, snow, or other ground features. Aerial photography also involves conditions like motion blur and atmospheric haze that are difficult to simulate. Finally, many aerial person detection systems use slicing-aided inference, which splits each frame into tiles so that small objects are easier to detect. Only a handful of studies~\cite{yan2026vfacamou,zhu2026rfa} have examined this setting, each addressing only some of these obstacles. Creating patch attacks that work against a detector when its underlying CV model is not known also remains a challenge. 

We present UnaWear,\footnote{Our code and dataset are available from the corresponding authors upon reasonable request.} which addresses all of these obstacles to optimize physical clothing-based patch attacks against aerial person detection systems. UnaWear employs a two-phase adversarial generator utilizing differentiable 3D rendering and a suite of augmentations. Our core contribution is a novel way to construct training samples. Previous 3D work has rendered synthetic clothed subjects composited onto an unrelated background, requiring simulated substitutes for illumination, shadows, blur, and other photographic conditions. In contrast, we employ chroma-keying inside a 3D modeling pipeline to constrain synthetic patterns to just the clothing regions we are designing. The rest of each frame remains as-is, including the person and photographic conditions. 

We test UnaWear on aerial footage of a mannequin subject across three natural terrains, training adversarial patterns for a hat and a sweater against either a single YOLOv8m model~\cite{jocher2023ultralytics} or an ensemble of YOLO models~\cite{redmon2016you}, then evaluating on held-out frames. When trained against the single model, the patterns achieve an overall attack success rate (ASR) of 83.3\%, remaining effective from all terrains and azimuths, from elevations between 50$^\circ$ and 90$^\circ$, and at ranges up to 18 meters, at which distance the detector can no longer reliably detect people.
When trained against the YOLO ensemble, the patterns achieve a higher ASR of 85.9\% against YOLOv8m and transfer to YOLOv8x and YOLOv9c (stronger models not used in training) with ASRs of 82.5\% and 84.6\%, respectively.
For context, prior ground-level clothing patch attacks report ASRs of 85.9\% at 3 meters~\cite{hu2023physically} and an average of 76\% from 3.5 to 41 meters~\cite{cheng2024full}, although differences in cameras, viewing angles, physical versus simulated evaluations, and ASR definitions make direct comparison difficult, as we discuss in Section~\ref{sec:results}.

Our contributions can be summarized as follows: 

\begin{enumerate}[topsep=0pt]
    \item The first wearable adversarial attack against aerial person detection shown to be effective across azimuth, elevation (including directly overhead), distance, and three natural terrains.
    \item A telemetry-grounded pipeline that renders candidate adversarial patterns onto chroma-keyed clothing in real aerial footage, so that only the patterns are synthetic while the subject's position and the ambient photographic conditions remain real.
    \item A novel frequency-bottleneck augmentation designed to increase the effective distance of patch attacks.
    \item Optimization of adversarial patterns against Slicing-Aided Hyper Inference (SAHI)~\cite{akyon2022slicing}, which, despite its prevalence in aerial detection~\cite{keles2022evaluation}, has yet to be studied in the context of patch attacks.
    \item A graybox evaluation showing that patterns trained against an ensemble of YOLO models transfer to stronger, held-out YOLO models, and outperform patterns trained against only the target model.
    \item An argument for using adversarially controlled pixels as a success metric, allowing for cleaner comparison and evaluation across existing and future work.
\end{enumerate}

\section{Related Work}

Table~\ref{tab:rw-comp} compares our approach with the most relevant related work across several important dimensions.  

\begin{table}[!tp]
\centering
\caption{Related Work Comparison.}
\label{tab:rw-comp}
\setlength{\tabcolsep}{4pt}
\renewcommand{\arraystretch}{1.15}
\resizebox{\textwidth}{!}{%
\begin{tabular}{lllcccclll}
\toprule
& & & \multicolumn{3}{c}{Knowledge} & & & \multicolumn{2}{c}{Evaluated Viewpoint} \\
\cmidrule(lr){4-6}\cmidrule(lr){9-10}
Method
& \begin{tabular}[c]{@{}l@{}}Synthetic\\Content\end{tabular}
& \begin{tabular}[c]{@{}l@{}}Illumination,\\Blur \& Atmos.\end{tabular}
& W & G & B
& \begin{tabular}[c]{@{}c@{}}Tiled\\Inf.\end{tabular}
& \begin{tabular}[c]{@{}l@{}}Distinct\\Terrains\end{tabular}
& Elevation & Azimuth \\
\midrule
\multicolumn{10}{l}{\textit{Ground-level attacks on person detectors}}\\
Thys~\cite{thys2019fooling}          & 2D patch   & 2D aug.      & \yes & \no  & \no  & \no & \no & n/r & n/r \\
AdvTshirt~\cite{xu2020adversarial}   & 2D warp    & 2D aug.      & \yes & \yes & \yes & \no & \no & n/r & $\le$30$^{\circ P}$ \\
AdvTexture~\cite{hu2022adversarial}  & 2D texture & 2D aug.      & \yes & \no  & \yes & \no & \no & eye-level$^{P}$ & 360$^{\circ P}$ \\
AdvCaT~\cite{hu2023physically}       & 3D subject & rand.\ light & \yes & \no  & \yes & \no & \no & eye-level$^{P}$ & 360$^{\circ D,P}$ \\
FDA~\cite{cheng2024full}             & 2D texture & DIC sim.     & \yes & \yes & \yes & \no & \no & n/r & front/back/side$^{P}$ \\
UV-Attack~\cite{li2025uv}            & 3D subject & rand.\ light & \yes & n/r  & \yes & \no & \no & 0--30$^{\circ D}$ & 360$^{\circ D}$ \\
Seq.-Level~\cite{zhou2025physically} & 3D subject & rand.\ light & \yes & n/r  & \yes & \no & \no & 40--75$^{\circ D,P\ast}$ & 360$^{\circ D,P}$ \\
AdvReal~\cite{huang2026advreal}      & 3D subject & relight      & \yes & n/r  & \yes & \no & \no & n/r & 360$^{\circ P}$ \\
AdvSerial~\cite{huang2026advserial}  & 3D subject & rand.\ light & \yes & n/r  & \yes & \no & n/r & 0--90$^{\circ D\ddagger}$ & 360$^{\circ P}$ \\
\midrule
\multicolumn{10}{l}{\textit{Aerial attacks on non-wearable targets}}\\
Den Hollander~\cite{den2020adversarial} & 2D patch & 2D aug.     & \yes & \no  & \no  & \no & \no    & overhead$^{D}$ & -- \\
Du~\cite{du2022physical}             & 2D patch   & weather aug. & \yes & \no  & \no  & \no & urban  & overhead$^{P}$ & -- \\
Hartnett~\cite{hartnett2022empirical} & 2D patch  & scale only$^{\P}$ & \yes & \no & \yes & \no & desert & overhead$^{P}$ & -- \\
AP-PA~\cite{lian2022benchmarking}    & 2D patch   & 2D aug.      & \yes & \yes & \yes & \no & n/r    & overhead$^{D}$ & -- \\
URAdv~\cite{xi2025uradv}             & 2D patch   & corruptions$^{\dagger}$ & \yes & \yes & \no & \no & n/r & n/r & -- \\
LFRAP~\cite{xi2025towards}           & 2D patch   & motion blur  & \yes & n/r  & n/r  & \no & n/r    & n/r & -- \\
\midrule
\multicolumn{10}{l}{\textit{Aerial attacks on person detectors}}\\
VFACamou~\cite{yan2026vfacamou}      & 3D subject & bkgd.\ est.  & \yes & \yes & \yes & \no & \no & n/r & n/r \\
RFA-Tex~\cite{zhu2026rfa}            & 2D mask    & blur + atmos. & \yes & \yes & \yes & \no & in/outdoor & n/r & 360$^{\circ P}$ (2\,m) \\
\textbf{UnaWear (us)} & \textbf{3D garment} & \textbf{captured}$^{\S}$ & \yes & \yes & \no & \yes & \textbf{3 natural} & \textbf{50--90$^{\circ D}$} & \textbf{360$^{\circ D}$} \\
\bottomrule
\end{tabular}}

\vspace{3pt}
{\footnotesize\raggedright
n/r~=~not reported.\par
\textit{Synthetic content:} 2D~patch/warp/texture~=~2D overlay on real images; 2D~mask~=~2D texture pasted into a segmented clothing mask; 3D~subject~=~rendered clothed subject composited onto a background; 3D~garment~=~rendered garment only, composited onto real footage.\par
\textit{Illumination, blur \& atmos.:} 2D~aug.~=~photometric augmentation; weather~aug.~=~simulated weather; rand.~light~=~randomized lighting; DIC~sim.~=~distant image converter simulation; relight~=~estimated relighting; bkgd.~est.~=~estimated from background; blur~+~atmos.~=~modeled blur and atmospheric shift.\par
\textit{Knowledge:} W/G/B~=~white-/gray-/black-box.\par
\textit{Evaluated viewpoint:} $^{D}$digital and $^{P}$physical evaluation; eye-level~=~camera at roughly head height; overhead~=~top-down imagery, angle not reported; --~=~not meaningful for overhead imagery of rigid objects.\par
\smallskip
$^{\ast}$Digital 40--70$^\circ$, physical 55--75$^\circ$.\par
$^{\dagger}$Weather, blur, noise, light spots, and shadows.\par
$^{\ddagger}$Simulation swept pitch through overhead (ASR~$\approx$57\% at 80--90$^\circ$); physical tests covered $\approx$10--45$^\circ$.\par
$^{\P}$EoT omitted except random rescaling for one patch.\par
$^{\S}$Scene illumination, shadow, atmosphere, motion blur, and sensor response are real; garment shading is randomized as EoT.\par}
\end{table}

\subsection{Physical AML Attacks on Person Detection}
In 2017, Brown et al.~\cite{brown2017adversarial} proposed adversarial patches, physical designs that when shown to image classifiers disrupt model outputs. In 2019, Thys et al.~\cite{thys2019fooling} applied this to person detection, with people holding patches printed on cardboard signs targeting YOLOv2. In 2020, Xu et al.~\cite{xu2020adversarial} printed patches on T-shirts, increasing flexibility. Since 2020, there have been efforts to improve real-world viability with generative priors~\cite{hu2021naturalistic}, occlusion robustness~\cite{cheng2024depatch}, and transferability~\cite{huang2023t,wu2020making}. 

These works share two recurring limitations. First, patches often work only over a narrow range of azimuths. Hu et al.~\cite{hu2022adversarial} called this the ``segment-missing problem.'' For example, Xu et al.~\cite{xu2020adversarial} only achieved $20 \degree$ of robustness. The second limitation is effective distance.
Hu et al.~\cite{hu2023physically} report an ASR above 61.5\% at distances below 4 meters, while Cheng et al.~\cite{cheng2024depatch} and Huang et al.~\cite{huang2026advreal} evaluate at no more than 4.5 meters. More recent work has begun to address the distance limitation for ground-level cameras~\cite{cheng2024full,zhu2026rfa}, which we discuss in Section~\ref{sec:attacking-at-range}.
In the aerial detection setting, however, these two limitations compound. Adversarial patterns must remain effective across elevation as well as azimuth, so the segment-missing problem manifests in two directions. As the camera moves directly overhead, less of a person's torso is visible, meaning T-shirts and signs facing forward are ineffective. 

\subsection{Texture-Based Attacks and Expandable Generators}
Hu et al.~\cite{hu2022adversarial} addressed the segment-missing problem by using textures that are effective in local crops, so as long as a piece of the texture is captured by the camera, the attack can succeed. They used a two-stage Toroidal-Cropping-based Expandable Generative Attack (TC-EGA) algorithm that first trains a fully convolutional generator to produce diverse patterns, then optimizes the latent. This two-stage generator, without toroidal cropping, serves as the core of our pipeline, which we modify and enrich with physical-to-digital and digital-to-physical considerations, differentiable 3D rendering, and a distance-aware frequency bottleneck. We also borrow self-ensemble methodology from Huang et al.'s T-SEA~\cite{huang2023t}, and environmental robustness augmentations from Xi et al.'s URAdv~\cite{xi2025uradv}.

In 2026, Zhu et al.~\cite{zhu2026rfa} argued that this type of generator alone was not good for fine-grained textures, and instead looked to decouple environmental adaptability from adversarial potency. We still choose to use the TC-EGA architecture due to its maturity, but note that this decoupled architecture is a promising area of future work.

\subsection{Patch Attacks at Range}
\label{sec:attacking-at-range}
Among the works addressing distance, Cheng et al.~\cite{cheng2024full} in 2024 noted that downscaling textures during optimization compromises the long range potential, and used a suite of techniques to get an average ASR of 76\% across distances from 3.5 to 41 meters. Zhu et al.~\cite{zhu2026rfa} in 2026 introduced a deterioration function to suppress fragile patterns, achieving success at distances of 25 to 45 meters on human-centered crops. However, using meters as a metric of success makes results hard to compare between studies. As we will discuss in Section~\ref{sec:pam}, the metric is dependent on attributes such as focal length, sensor pitch, viewing angle, and subject size. A torso at 41 meters through a smartphone camera and a hat at 15 meters through a drone camera are incomparable in this regard. We therefore use the number of adversarially controlled pixels visible to the detector as our core metric instead.

For overhead cameras, effective attacks at range have proven especially difficult. In 2022, Hartnett et al.~\cite{hartnett2022empirical} targeted vehicle detectors with patches, but reported no successful attacks in drone footage from 400 feet overhead. They attributed this to sensitivity, as rescaling a patch or image by a factor of 0.895 completely broke the attack. Scale robustness is a key open problem in the literature. We discuss this line of work further in Section~\ref{sec:rw-air}.

\subsection{3D Modeling of Clothes}

Returning to the problem of angular robustness, 3D integration represents a growing area of work. Maesumi et al.~\cite{maesumi2021learning} in 2021 placed a texture atlas on sampled faces to render under various poses and angles. Hu et al.~\cite{hu2023physically} in 2023 introduced a topological projection with a thin-plate-spline warp to render plausible texture-map deformations. Huang et al.~\cite{huang2026advreal} in 2026 jointly optimized over 2D and 3D samples, while Li et al.~\cite{li2025uv} used a dynamic NeRF instead of an explicit mesh. Zhou et al.~\cite{zhou2025physically} in 2025 used SMPL motion with HOOD simulations.
Yan et al.~\cite{yan2026vfacamou} in 2026, the most similar work to our own, combined UV-volume rendering with a diffusion texture generator specifically for drone reconnaissance. Huang et al.~\cite{huang2026advserial} in 2026 also optimized 2D and 3D samples for high-angle infrastructure pedestrian detectors.

All the previous work listed shares one major limitation. They render the person independent of the scene, and composite the person onto a background. Thus, they have to synthetically compensate for all physical effects. For example, Hu et al.~\cite{hu2023physically} and Zhou et al.~\cite{zhou2025physically} randomized lighting and cloth parameters, Yan et al.~\cite{yan2026vfacamou} estimated background illumination with a pretrained estimator, and Huang et al.~\cite{huang2026advreal} optimized contrast and brightness against an SSIM objective. This makes the patches fragile: Huang et al.'s~\cite{huang2026advreal} evaluation of AdvCaT and NatPatch under more realistic conditions resulted in ASR dropping to 0.00\% and 6.06\%, respectively. 

Huang et al.~\cite{huang2026advreal} is, to our knowledge, the only work that attempts to match the rendered person's placement and viewpoint to the real scene, but they do so by estimating from bounding-boxes sampled from background images rather than by empirical observations. Our approach improves on this by retaining the real subject and scene, rendering candidate patterns using measured drone telemetry, and recovering clothing regions by chroma-keying. Thus, rather than synthetically accounting for person location, pose, ground contact, shadow, atmosphere, blur, and sensor response, our pipeline preserves them faithfully and realistically by construction. Unlike Hu et al.~\cite{hu2023physically}, Huang et al.~\cite{huang2026advreal}, Li et al.~\cite{li2025uv}, and Zhou et al.~\cite{zhou2025physically}, however, our footage of a rigid mannequin does not capture clothing deformation or variation in pose, which we discuss in Section~\ref{sec:disc-fw}.

\subsection{Patch Attacks against UAVs}
\label{sec:rw-air}
Most aerial patch attack research has targeted vehicles~\cite{du2022physical} or aircraft~\cite{den2020adversarial,lian2022benchmarking}. Attacking at range remains a common obstacle in all cases. In 2025, Xi et al.~\cite{xi2025uradv} found a way to gain distance using nested optimization, while Xi et al.~\cite{xi2025towards} addressed the same problem with a Fourier-domain frequency separation. Both works motivate our frequency-bottleneck augmentation approach. 

The only aerial studies of adversarial clothing are Yan et al.~\cite{yan2026vfacamou} and Zhu et al.~\cite{zhu2026rfa} in 2026. Yan et al.~\cite{yan2026vfacamou} sampled viewing angles from a narrow band, and do not report a quantitative breakdown by distance nor how they address the effective distance problem. Zhu et al.~\cite{zhu2026rfa} evaluated out to 45 meters, but their multi-angle experiments were conducted only at 2 meters and did not report elevation. Like Zhou et al.~\cite{zhou2025physically}, neither study tested attacks from directly overhead. Huang et al.~\cite{huang2026advserial} did so only in simulation. Furthermore, no prior work has compared attacks across different natural terrain backgrounds.

Aerial detection systems (e.g., drones and UAVs) often do not run inference on full-resolution images directly. Slicing-Aided Hyper Inference (SAHI), proposed by Akyon et al.~\cite{akyon2022slicing} in 2022, breaks an image into overlapping tiles and runs inference on each, allowing it to pick up on smaller objects. In 2025, Li et al.~\cite{li2025we} showed that objects hidden by adversarial patches in a full image can often still be found in smaller regions, indicating that SAHI could act as a defense against patch attacks. However, no prior work has attacked SAHI or tiled inference more broadly. Our differentiable SAHI integration addresses this gap.

\section{Methodology}

\begin{figure}
    \centering
    \includegraphics[width=1\linewidth]{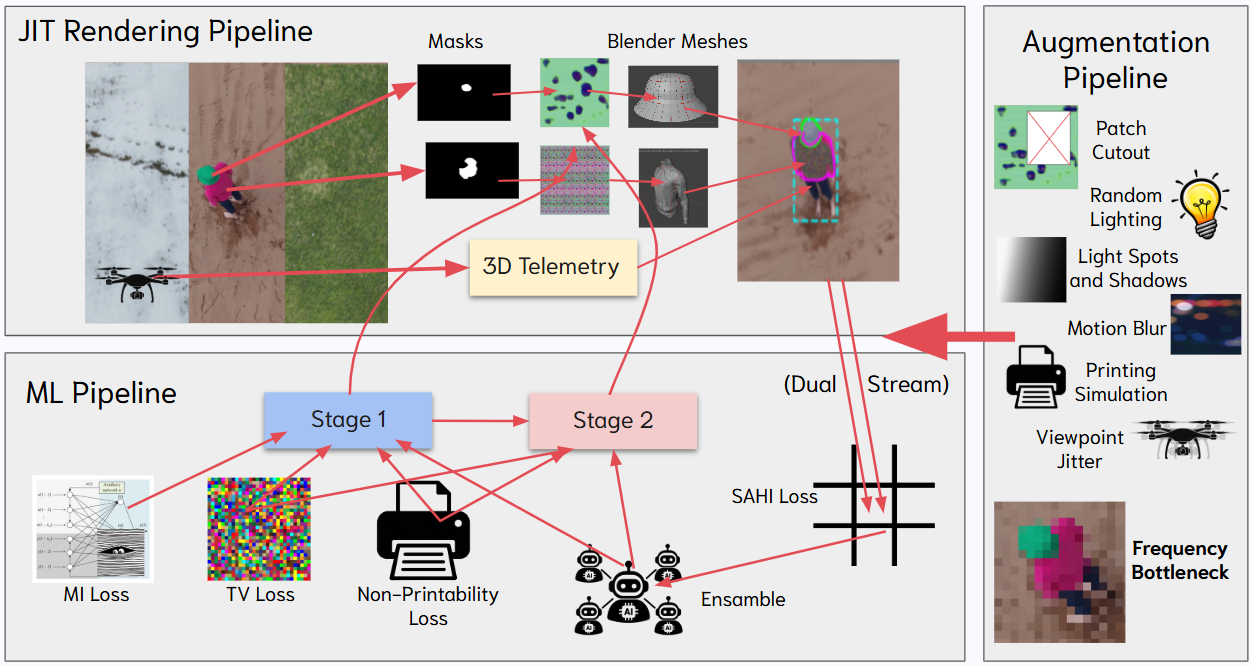}
    \caption{Representation of how the different pipelines interact.}
    \label{fig:meth}
\end{figure}

Figure~\ref{fig:meth} summarizes our methodology.

\subsection{Threat Model}
Our motivation is protecting individuals from automated surveillance, so we consider our adversary $\mathcal{A}$ to be a person detector operating on a video stream. $\mathcal{A}$ has an overhead viewpoint at distances between 2 and 28 meters and at vertical elevations between 50 and 90 degrees with respect to the person it is trying to detect,~$\mathcal{P}$. $\mathcal{A}$ may run inference on full frames or with slicing-aided inference.

The only control $\mathcal{P}$ has is the pattern printed on their clothes. $\mathcal{P}$ may print arbitrary designs on their clothes, but they cannot alter the detector, training data, inference pipeline, or environment/scene they are in. Furthermore, the clothes must be practical and reasonably comfortable.

We evaluate two different knowledge models. In the whitebox setting, $\mathcal{P}$ knows the exact model $\mathcal{A}$ is using, for example, YOLOv8m trained on the COCO dataset~\cite{lin2014microsoft}. In the graybox model, $\mathcal{P}$ knows the family of models $\mathcal{A}$ is using. For example, $\mathcal{P}$ may know $\mathcal{A}$ is using a YOLO model, but not which one. Although we do include transferability experiments, we do not claim blackbox effectiveness, which we discuss further in Section~\ref{sec:disc-fw}.

\subsection{Dataset Construction}
\label{sec:dataset-constr}

\subsubsection{Video Capture.}

To construct our dataset, we used a DJI Mini 5 Pro quadcopter drone to record footage of a 6-foot-tall mannequin.\footnote{Video captured by a Part 107 licensed operator adhering to all Federal Aviation Administration (FAA) rules and regulations.} We used a mannequin, rather than a human subject, to ensure consistency and control of telemetry measurements and to ensure that we could share our dataset without privacy concerns. The mannequin wore a green bucket hat and a pink sweater, which were used as chroma-keys, as they are easily separable in HSV space for automated masking rather than manual annotation. 

\begin{figure}
    \centering
    \includegraphics[width=.9\linewidth]{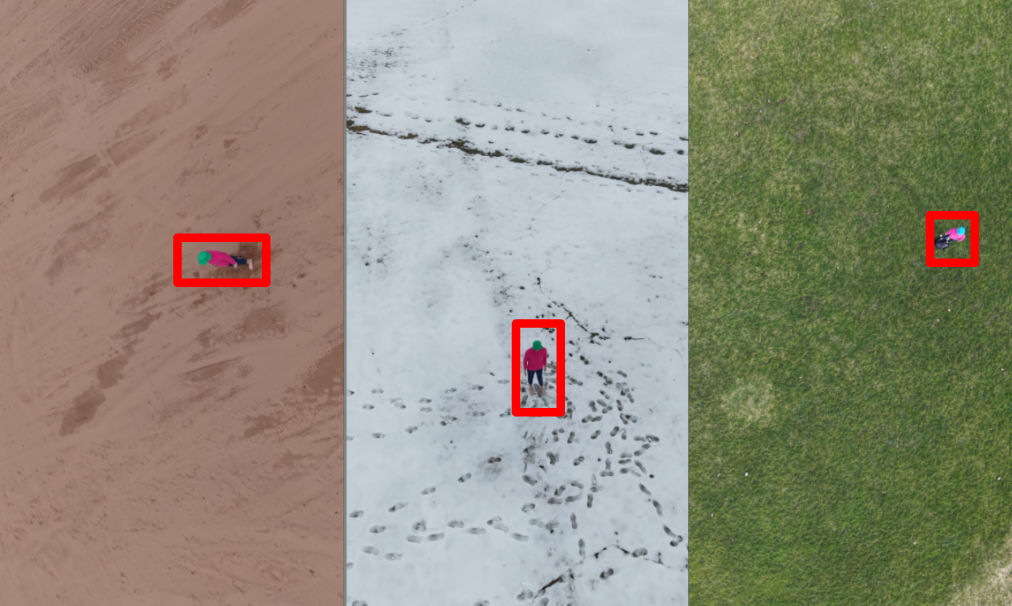}
    \caption{Drone Capture of Mannequin with Chroma-Keyed Clothing on Sand, Snow, and Grass}
    \label{fig:3envcapture}
\end{figure}

As shown in Figure~\ref{fig:3envcapture}, we captured footage at three sites with distinct backgrounds: grass, sand, and snow. We did this to ensure any adversarial clothes we produce remain environmentally robust, and to counter the optimizer's tendency to choose the path of least resistance and attempt to camouflage against a single background. The drone was flown in programmed orbits around the mannequin at a range of altitudes and lateral offsets, producing elevation angles between 20 and 90 degrees at distances between 2 and 28 meters. Frames were then extracted at 5 frames per second. This resulted in 6,055 4K resolution frames (1,974 grass, 2,391 sand, and 1,690 snow).

\subsubsection{Viewpoint Recovery.}

We first obtained decrypted flight logs containing viewpoint telemetry from the drone and used timestamps to align the recorded videos to this telemetry. Each flight session began by hovering the drone directly over the mannequin to determine the mannequin's position ($\phi_m$, $\lambda_m$), where $\phi$ and $\lambda$ are latitude and longitude in degrees. For every frame, we then take the drone position ($\phi_d$, $\lambda_d$) and compute lateral (horizontal) distance $d_{\text{lat}}$ to the mannequin using the haversine formula, and the slant distance $d$ with the Pythagorean theorem. This immediately gives us the elevation of the camera relative to the mannequin, $\theta$, and the compass bearing from the mannequin to the camera, $\psi$.
An elevation of $\theta=90^\circ$ means the drone is directly overhead and $\psi$ is undefined, and $\theta=0^\circ$ means it is at the same height as the mannequin. When the lateral distance is below 0.5 meters, we substitute the camera's gimbal yaw $\gamma$ for $\psi$. 

It is important to note that $\psi$ is a geographic bearing in a different frame of reference than the mannequin. We therefore define the azimuth as $\psi'=(\psi - \psi_0) \bmod 360^\circ$ where $\psi_0$ is the direction the mannequin faces (in our case, it was deliberately always magnetic north). Thus, $\psi'=0$ means the camera is in front of the mannequin. Magnetic declination creates an offset, rotating the rendered clothes by a negligible fixed amount rather than adding variable noise, which we do not correct for.

\subsubsection{Locating the Clothes and Subject.}
We locate the sweater and hat by masking on their distinct HSV values (in OpenCV units, $H \in [30, 90]$, $S, V \geq 40$ for the hat, $H \in [145, 180] \cup [0, 12]$, $S \geq 100$, $V \geq 50$ for the sweater). Each mask is morphologically closed and opened with a $5\times 5$ kernel, reduced to its largest connected component, dilated to recover pixels lost to compression, and reduced again to its largest connected component. We exclude samples where the hat is less than 200 pixels, the sweater is less than 300 pixels, or the hat and sweater combined cover less than 0.5\% of the subject's bounding box.

To obtain ground truth bounding boxes for the mannequin, we apply a COCO-trained YOLOv8m detector to the full frame and to a SAHI configuration with 960 pixel tiles at 30\% overlap. We merge the results by non-maximum suppression at an IoU of 0.5, and take the box with the greatest overlap with the clothes. We then restrict the clothing masks to this bounding box.

\subsection{JIT Sample Generation}
\label{sec:jit}

Each training sample is generated in three steps: a candidate pattern from the generator (Section~\ref{sec:ml-pipeline}) is applied to 3D meshes of the clothing, the meshes are rendered from the frame's recorded viewpoint, and the result is composited back onto the frame at the location of the clothing masks from Section~\ref{sec:dataset-constr}.

\subsubsection{Clothing Meshes.} 
We modeled the hat and sweater as 3D meshes in Blender by hand using the real objects as a reference point. Each mesh has a fixed UV map that assigns every point on its surface a location in a 2D texture, so the generator's patterns can be wrapped directly onto the clothing. The resulting patterned mesh is then passed to the renderer.

\subsubsection{Rendering.}
We render the patterned meshes with PyTorch3D's~\cite{ravi2020accelerating} differentiable rasterizer at $512 \times 512$ with a single face per pixel.
In the renderer's coordinate system, we define $+Y$ as up, $+X$ as east, and $-Z$ as north. The clothing meshes are rotated so that their front faces $-Z$, or the camera direction at $\psi'=0$.

We place the renderer's camera eye $\mathbf{e}$ by converting the elevation $\theta$ and azimuth $\psi'$ from Section~\ref{sec:dataset-constr} into Cartesian coordinates:
\begin{equation*}
    \mathbf{e} = d_c(\cos(\theta)\sin(\psi'), \sin(\theta),-\cos(\theta)\cos(\psi'))
\end{equation*}
\noindent where $d_c$, the distance from the renderer's camera to the mesh, is fixed at 2.5 mesh units rather than the slant distance. The renderer therefore only needs to  render the patterned clothing from the correct direction. 
We construct the renderer's camera's rotation matrix $R$ from the drone camera's gimbal yaw $\gamma$ and pitch $\rho$, and set its translation vector to $t=-\textbf{e}^\top R$:
\begin{equation*}
R =
\begin{pmatrix}
-\cos(\gamma) & 0 & -\sin(\gamma) \\
-\sin(\rho)\sin(\gamma) & \cos(\rho) & \sin(\rho)\cos(\gamma) \\
\cos(\rho)\sin(\gamma) & \sin(\rho) & -\cos(\rho)\cos(\gamma)
\end{pmatrix}^\top
\end{equation*}
\noindent Mesh scale $s$ is then calculated using a calibrated linear map on the slant distance:
\begin{equation*}
s(d)=s_{{\max}}-\operatorname{clip}\left(\frac{d-d_{{\min}}}{d_{{\max}} - d_{{\min}}}, 0, 1\right)(s_{{\max}} - s_{{\min}})
\end{equation*}
\noindent where $s_{{\min}}=0.3$, $s_{{\max}}=1.2$ (hand-calibrated), and $d_{{\max}}$ and $d_{{\min}}$ are the endpoints of the observed distances. Thus, the nearest frames render the clothes at $s_{{\max}}$ and the furthest render at $s_{{\min}}$.

The rendered clothing is lit by a point light with fixed ambient, diffuse, and specular coefficients of 0.5, 0.3, and 0.2 respectively. We do not attempt to match the lighting to the illumination in the video footage, and instead treat it as an expectation-over-transformation (EoT) variable, consistent with Athalye et al.~\cite{athalye2018synthesizing}. For each mini-batch, the light is placed uniformly at random with $x, z \in [-1, 1]$ and $y \in [1, 3]$ in renderer units. For evaluation, we use a fixed light at $(0, 2, 0)$ with coefficients 0.85, 0.1, and 0.05. The lighting and shadows elsewhere in the frame are already present.

\subsubsection{Compositing.}
\begin{figure}
    \centering
    \includegraphics[width=.9\linewidth]{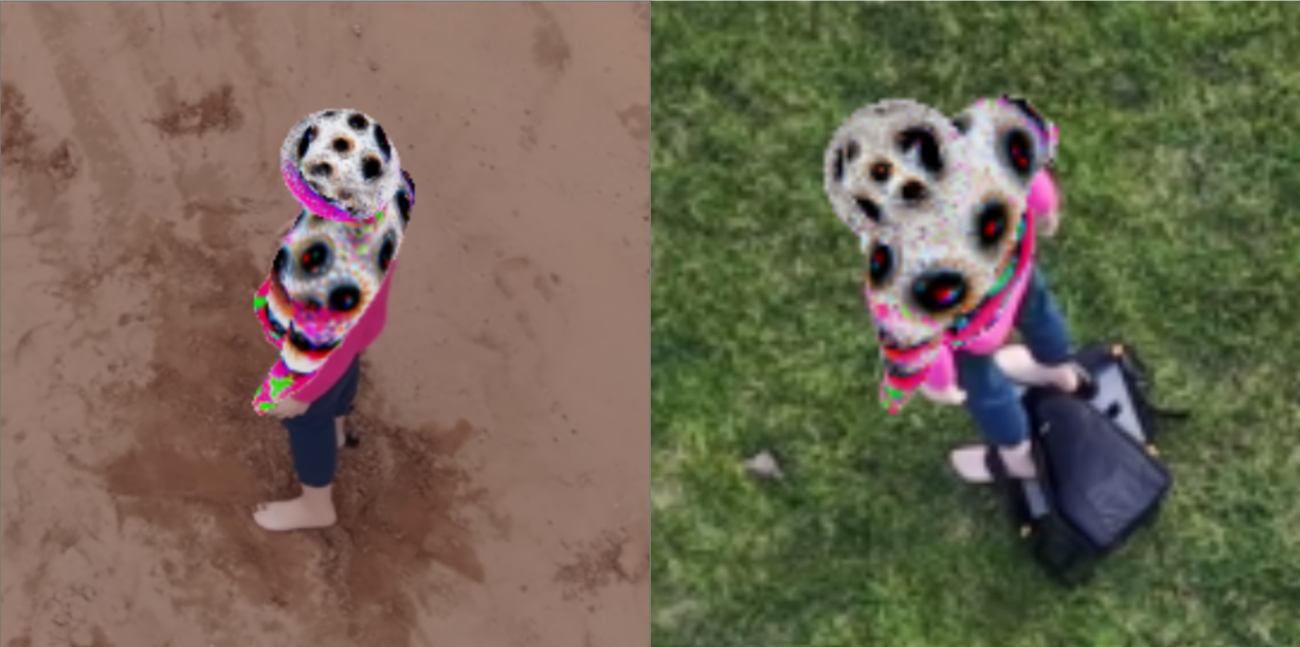}
    \caption{Example composited frames. The rendering may not exactly cover the chroma-keyed region due to noise in telemetry capture.}
    \label{fig:sbs}
\end{figure}

The $512\times 512$ rendering is then cropped to its nonzero alpha channel to remove empty space around the clothing. The result is then scaled so that the rendered area matches the area of the clothing mask from Section~\ref{sec:dataset-constr} and placed at the mask's centroid. 
For a rendered design $R_g$ with alpha channel $A_g$, we blend it into a video frame $I$ using Hadamard products:
\begin{equation*}
    I' = (1-A_g) \odot I + A_g \odot R_g
\end{equation*}
\noindent The render is not clipped to the clothing mask, so the rendered clothes cover the entire space they would occupy in 3D, even if that extends past the chroma-keyed region of the video frame.  
Everything outside of $A_g$ remains unchanged from the original video frame, so the only synthetic content is the rendered clothing. Figure~\ref{fig:sbs} shows an example JIT composite.

\subsection{The ML Pipeline}
\label{sec:ml-pipeline}

Our ML pipeline creates adversarial patterns in two stages. First, we train a fully convolutional generator network for each garment to produce candidate patterns. Second, we fix the generators and optimize their latent inputs to find the best patterns.
In both stages, each candidate pattern is rendered and composited as in Section~\ref{sec:jit}, and scored by an objective combining the detector's response with printability penalties.

\subsubsection{Stage 1: Generator Networks.}

We generate candidate patterns using a fully convolutional network (FCN) inspired by Hu et al.~\cite{hu2022adversarial}. A spatial latent input $z \in \mathbb{R}^{128 \times 9 \times 9}$, sampled from a standard normal distribution, is passed through one \mbox{$3 \times 3$} convolution and five stride-2 transposed convolutions. The initial convolution produces 512 output channels, and the transposed convolutions produce 512, 256, 128, 64, and 32 output channels. At each layer, we apply batch normalization and a $\texttt{LeakyReLU}$ activation. We then pass the result through a final $3 \times 3$ convolution with 3 output channels and a $\texttt{tanh}$ activation, rescaled to $[0,1]$, so the final output is $288 \times 288$ pixels. We call this result $G(z)$. We initialize weights with the Kaiming scheme~\cite{he2015delving}, and we use separate generator networks for the hat and sweater. 

To ensure that the generator output depends on the latent input, we also use Hu et al.'s~\cite{hu2022adversarial} auxiliary network strategy, employing mutual information based on the Jensen-Shannon estimator~\cite{hjelm2018learning} (for the texture, three stride-2 convolutions, and for the latent, one convolution, pooled and concatenated into a $512 \rightarrow 256 \rightarrow 1$ MLP). Our auxiliary network $G_{\texttt{aux}}$ minimizes loss
\begin{equation*}
\mathcal{L}_{\text{MI}}=\mathbb{E}_{z}\left[\operatorname{softplus}(-G_{\text{aux}}(G(z), z))\right] + \mathbb{E}_{z, \tilde{z}}\left[\operatorname{softplus}(G_{\text{aux}}(G(z), \tilde{z}))\right]
\end{equation*}
\noindent where $\operatorname{softplus}(x)=\log(1 + e^x)$, $\tilde{z}$ is a different latent input drawn from the same minibatch, and $\mathbb{E}$ is the average over the minibatch. The first term rewards high scores on matched pairs of latent inputs and the second term penalizes high scores on mismatched pairs, so $G_{\text{aux}}$ forces $G$ to make $G(z)$ depend on $z$. 

We train Stage 1 to minimize the full loss function $\mathcal{L}$ (defined below), which scores rendered and composited frames against a target detector or ensemble of detectors. We train for 150 epochs with a batch size of 4. We use the Adam optimizer~\cite{kingma2014adam} with $\eta = 2 \times 10^{-4}$ and $\beta = (0.5, 0.999)$ for $G$ and $\eta=10^{-3}$ for $G_{\text{aux}}$. We clip gradient norms to 1. As a warm-up to produce diverse patterns, the first 5 epochs have no detector loss $\mathcal{L}_\text{det}$ (defined below). 

\subsubsection{Stage 2: Direct Latent Optimization.}

For Stage 2, we optimize the latent input directly at $\eta = 5\times10^{-3}$ for 20000 iterations, dropping $\mathcal{L}_{\text{MI}}$. We essentially freeze the generators by reducing their learning rate to $\eta = 5\times10^{-5}$. We also allow for cosine annealing warm restarts~\cite{loshchilov2016sgdr} (with first cycle length $T_0$ set to one third of the schedule, $\eta_{\min} = 10^{-5}$), and we track the exponential moving average of the loss ($\alpha = 0.01$), keeping the intermediate pattern with the lowest average rather than the output of the final iteration. 

\subsubsection{Detector Loss.}

For each frame, we reduce the detector's raw person-class logits to the mean of the 25 largest. This targets the highest-confidence evidence for a person anywhere in the frame without needing to match bounding boxes, and retains the gradient from potential runner-up logits that a single maximum would miss. For the graybox setting, we pool the loss over an ensemble of detectors.

In order to ensure that the patterns are robust to camera distance, we employ a dual-stream distance-weighted augmentation to the normal detector loss. In other words, for each frame we run inference against both the full frame and a cropped version where the person takes up a large part of the frame. The cropped sample ensures that the gradients do not get stuck, while the full frame ensures that the patch works at distance. If we were to use just the full frame, the patterns on the clothing could cover too few pixels of the detector's input to produce a useful gradient. We combine these signals using a distance weighting so that the cropped image becomes less important at range, as at that distance, the full-frame is what we want to target: 
\begin{equation*}
w_i^{\text{crop}}=\max(0.3, 0.8(1-\frac{d_i-3}{15})) \qquad w_i^\text{full}=b(e_i)+0.15 \cdot \operatorname{clip}(\frac{d_i-8}{7}, 0, 1) 
\end{equation*}
\noindent where $b(e_i)$ is a per-environment base weight. This gives us the full detector loss for a mini-batch $B$:
\begin{equation*}
\mathcal{L}_{\text{det}}=\frac{1}{|B|}\sum_{i}\kappa(e_i)\left[\frac{w_i^{\text{crop}}}{w_i^{\text{crop}} + w_i^{\text{full}}}\mathcal{L}_i^{\text{crop}} + \frac{w_i^{\text{full}}}{w_i^{\text{crop}} + w_i^{\text{full}}}\mathcal{L}_i^{\text{full}}\right]
\end{equation*}
\noindent where $\kappa(e_i)$ is a hand-tuned per-environment multiplier for each environment $e_i \in \{\texttt{grass}, \texttt{snow}, \texttt{sand}\}$ that up-weights backgrounds where the attack is empirically harder ($0.5$, $1.0$, $1.8$ for grass, snow, sand). This $\mathcal{L}_{\text{det}}$
is then pooled over an ensemble in the graybox scenario. Training batches are drawn by weighted sampling to over-sample distant frames and rebalance unequal environment sizes with weights $q_i \propto \operatorname{clip}(d_i / 5, 1, 2.5) \cdot (\max_e n_e / n_{e_i})$ where $n_{e_i}$ is the number of training frames from frame $i$'s environment.

\subsubsection{Printability Constraints.}

We constrain our pipeline to generate patterns that are actually printable by adding two penalties based on existing strategies~\cite{sharif2016accessorize,thys2019fooling}.

We first penalize patterns with high total variation:
\begin{equation*}
    \mathcal{L}_{\text{TV}} = \frac{1}{2}\left[\overline{\left(G(z)_{c, i+1, j}-G(z)_{c,i,j}\right)^2} + \overline{\left(G(z)_{c, i, j+1} - G(z)_{c,i,j}\right)^2}\right]
\end{equation*}
\noindent where $G(z)_{c,i,j}$ represents the value of the channel $c$ at row $i$ column $j$, and the bar represents the mean over all indexed pairs. 

We then penalize colors that are difficult to print using hinges on per-pixel saturation and value. We set $\epsilon=10^{-8}$, $v_{i,j}=\max_cG(z)_{c,i,j}$ (pixel HSV value), and  $u_{i,j}=(v_{i,j}-\min_cG(z)_{c,i,j}) / (v_{i,j} + \epsilon)$. The non-printability score (NPS) penalty is then
\begin{equation*}
    \mathcal{L}_{\texttt{NPS}} = \overline{[uv-\tau_{uv}]_+} + \overline{[u-\tau_u]_+} + \overline{[v-\tau_{v}^{\max}]_+} + \overline{[\tau_{v}^{\min}-v]_+}
\end{equation*}
\noindent where $[x]_{+} = \max(x, 0)$, and we set hand-tuned thresholds $\tau_{uv} = 0.70$, $\tau_{u} = 0.85$, $\tau_{v}^{\max} = 0.95$ and $\tau_{v}^{\min} = 0.08$.
Finally, we simulate printing variation by adding multiplicative and additive noise to the pattern. 

The full loss function is therefore 
\begin{equation*}
    \mathcal{L} = \mathcal{L}_{\text{det}} + \lambda_\text{TV}\mathcal{L}_{\text{TV}} + \lambda_\text{NPS}\mathcal{L}_{\text{NPS}} + \lambda_\text{MI}\mathcal{L}_{\text{MI}}
\end{equation*}
\noindent where $\lambda_\text{TV}=0.1$, $\lambda_\text{NPS}=0.01$, and $\lambda_{\text{MI}} = 0.5$ in Stage 1, but $\lambda_{\text{MI}} = 0$ in Stage 2.

\subsubsection{Frequency Bottleneck Augmentation.}

Adversarial patterns that work up close often fail at distance. For example, Hartnett et al.~\cite{hartnett2022empirical} attributed the failure of their aerial patches to scale sensitivity. Prior work has addressed this using a degradation model~\cite{cheng2024full}, a function to suppress fragile structure~\cite{zhu2026rfa}, or filtering the patch spectrum~\cite{xi2025towards}.

So far, our pipeline addresses distance using two mechanisms: weighted sampling that favors distant frames and the distance-weighted dual-stream detector loss. We now introduce a third mechanism, which we call Frequency Bottleneck Augmentation, that reduces fine details in patterns to simulate the loss of resolution at range. We define a bottleneck function $\mathcal{B}_k$ as a bilinear downsample to $k \times k$ ($\mathcal{D}_k$) followed by an immediate upscaling to $288 \times 288$ ($\mathcal{U}_{288}$):
\begin{equation*}
    \mathcal{B}_k(G(z)) = \mathcal{U}_{288}(\mathcal{D}_k(G(z)))
\end{equation*}

Applying $\mathcal{B}_k$ before rendering means that only pattern details that survive the downsampling contribute to the loss, so the optimizer doesn't create patterns with details that fail at long distances. We then schedule $k$ across Stage 1, with $k=64$ for the first 50 epochs, $k=96$ for the next 50 epochs, and $k=128$ for the last 50 epochs. We set $k=128$ for all of Stage 2. This incentivizes the generator to produce patterns that work at a distance from the start. 

We also apply viewpoint and scale jitter, as well as additional augmentations from Huang et al.~\cite{huang2023t} and Xi et al.~\cite{xi2025uradv}: patch cutouts, Gaussian highlights, and directional shadow bands.

\subsubsection{Attacking SAHI.}

To attack SAHI, we first implement a differentiable version to employ during patch training. For a tile size $S$ with an overlap $o$ we lay out the tiles at stride $\lfloor S(1 - o) \rfloor$. Each non-degenerate tile is cropped, resized, and scored with the gradient flowing back through the crop into the pattern. 

Per-tile scores $c_t$ are then aggregated using a smooth maximum (with $\sigma = 5$):

\begin{equation*}
    \mathcal{L}_\text{SAHI} = \frac{1}{\sigma} \log \sum_{t}e^{\sigma c_t}
\end{equation*}

\noindent so that a single detecting tile is enough to dominate the loss. We rank tiles by confidence and back-propagate through the hardest tile and two others sampled at random, bounding cost per step. This value then feeds into the $\mathcal{L}_i^{\text{full}}$ term of $\mathcal{L}_\text{det}$.

\subsection{Fabrication}

To convert the produced textures into a printable sewing pattern, we first find each clothing mesh's UV islands using a breadth-first search (BFS) over the face-adjacency graph in UV space. We then calculate the physical size of these islands using scale factor $\sqrt{A_{3D} / A_{UV}}$, where $A_{3D}$ and $A_{UV}$ are the island's area on the 3D mesh and in UV space. We convert the result to inches using a mesh-unit-to-inch constant. Each island is rasterized and outlined with a cut line. We then divide the UV map over $8.5 \times 11$-inch pages.

These pages can be printed on inkjet fabric sheets using standard household printing equipment, then sewn together by hand or with a sewing machine to create adversarial clothing that can be worn to evade person detection.

\section{Results}
\label{sec:results}

\begin{figure}
    \centering
    \includegraphics[width=.9\linewidth]{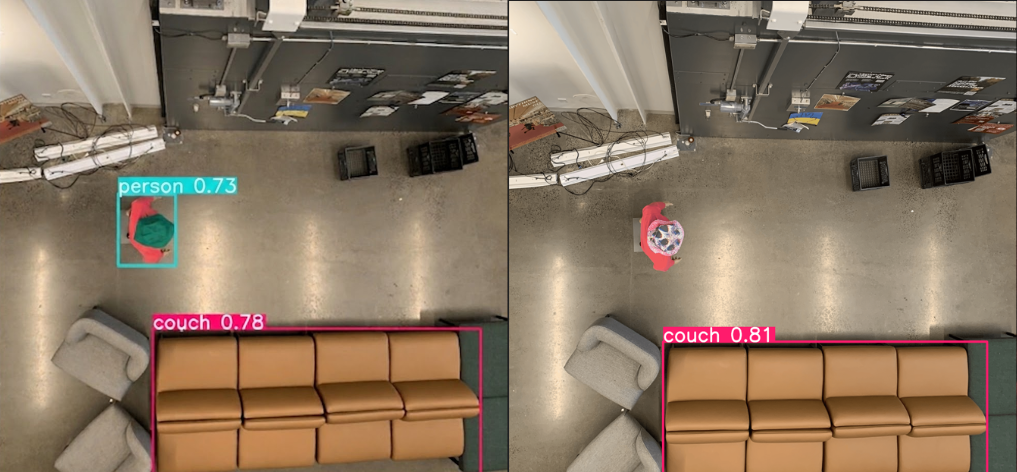}
    \caption{Physical Demonstration with Printed Adversarial Hat. With a non-adversarial solid-color hat (left), a person is detected by YOLOv8m with confidence 0.73. With the adversarial hat (right), no person is detected.}
    \label{fig:physical}
\end{figure}

As a qualitative demonstration, Figure~\ref{fig:physical} shows a printed adversarial hat produced by our pipeline that evades person detection in a physical setting.

\subsection{Evaluation Methodology}

We use a random-seeded $80/20$ train-test split of frames stratified by environment. Our primary metric is attack success rate (ASR) conditioned on baseline detectability:
\begin{equation*}
    \operatorname{ASR}(\tau) = \frac{|\{i:c_i^{\text{base}} \ge \tau \land c_i^{\text{attack}} < \tau \}|}{|\{i:c_i^{\text{base}} \ge \tau\}|}
\end{equation*}
\noindent where $\tau$ is the threshold, and $c^{\text{base}}_i$ and $c^{\text{attack}}_i$ are maximum person-class confidences on the frame $i$ without and with the adversarial pattern, respectively. This way, frames where the detector never detected a person in the first place are excluded, a stricter interpretation than that of Yan et al.~\cite{yan2026vfacamou}.
We use $\tau = 0.5$ unless otherwise noted, and report the attack against the hat and sweater together. We evaluate at two configurations: a full-frame evaluation that matches physical deployment and a cropped evaluation with frames cropped to the mannequin's bounding box. We evaluate against YOLOv8m in the whitebox setting and against an ensemble of YOLO models (enumerated in Section~\ref{sec:grayres}) in the graybox setting. 

The overarching goal of our evaluation is to validate the UnaWear pipeline. 
Because we sampled frames at 5 fps from circular orbits, frames that are close together in time are very similar. This means that our reported ASRs do not necessarily generalize to unseen flights. We therefore treat these results as validation of the pipeline rather than as estimates of performance on new flights.
Evaluation on held-out flights, human-subjects studies involving participants with a diversity of physical features, ablation experiments, and side-by-side comparisons against existing methods run on identical UAV and camera hardware are the most immediate directions for future work, which we discuss further in Section~\ref{sec:disc-fw}.

\subsection{Viewing Angle Robustness}

\begin{figure}
    \centering
    \includegraphics[width=.9\linewidth]{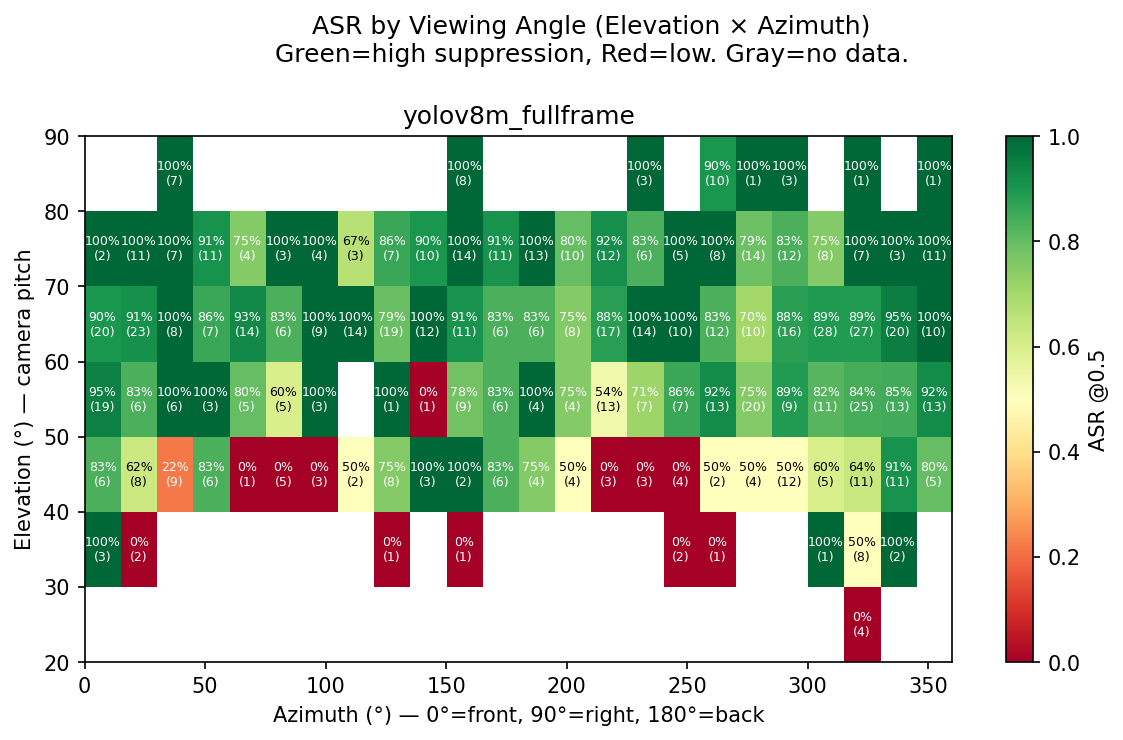}
    \caption{ASR at Varying Elevations and Azimuths}
    \label{fig:ang_heat}
\end{figure}

Figure~\ref{fig:ang_heat} shows a heatmap of ASR across elevations and azimuths. The adversarial garments remain widely effective across all $360^\circ$ of azimuth. In terms of elevation, the attack is also successful, especially at overhead angles where the hat is most visible. The effectiveness drops below $50^\circ$, which is expected: as the camera looks at the person more horizontally, it becomes harder to suppress person detection, especially when only the hat and torso, not the face or legs, are adversarially controlled. Performance at lower elevations is also weaker because our threat model and dataset focused on higher angles, leading to fewer training frames at lower angles. Furthermore, since $\theta = \operatorname{arctan2}(\Delta h, d_{\text{lat}})$, elevation and range are not independent. Shallow elevations correspond to further distances, so these bands have some of the most distant frames, which are harder to attack.

\subsection{Range and Terrain}
\label{sec:res-range}

Table~\ref{tab:white_range} shows how ASR changes at different ranges. It is clear that ASR does decrease with range, going from 92.1\% at 2--5 meters to 74.5\% at 12--18 meters. After 18 meters, ASR falls further. It is important to note, however, that baseline detection rate (the frames where the detector finds a person without the adversarial clothing) falls more sharply than ASR. At 12--18 meters, baseline detection is only 63.4\%, dropping to 24.1\% beyond 18 meters. In this light, our patch attack is successful, and remains effective until person detection itself becomes unreliable.  

\begin{table}
\centering
\caption{Whitebox YOLOv8m, full-frame results for $\tau = 0.5$.}
\label{tab:white_range}
\begin{tabular}{lccccc}
\toprule
Range (m) & Frames & Baseline det. & Det.\ rate & Suppressed & ASR \\
\midrule
2--5 & 308 & 254 & 82.5\% & 234 & 92.1\% \\
5--8 & 399 & 328 & 82.2\% & 270 & 82.3\% \\
8--12 & 259 & 186 & 71.8\% & 151 & 81.2\% \\
12--18 & 216 & 137 & 63.4\% & 102 & 74.5\% \\
18--28$^{*}$ & 29 & 7 & 24.1\% & 3 & 42.9\% \\
\midrule
All & 1211 & 912 & 75.3\% & 760 & 83.3\% \\
\bottomrule
\end{tabular}

{\footnotesize $^{*}$Reported for completeness, but based on insufficient baseline detections to have meaning, as the detector itself fails at this range}
\end{table}

\begin{figure}
    \centering
    \includegraphics[width=.8\linewidth]{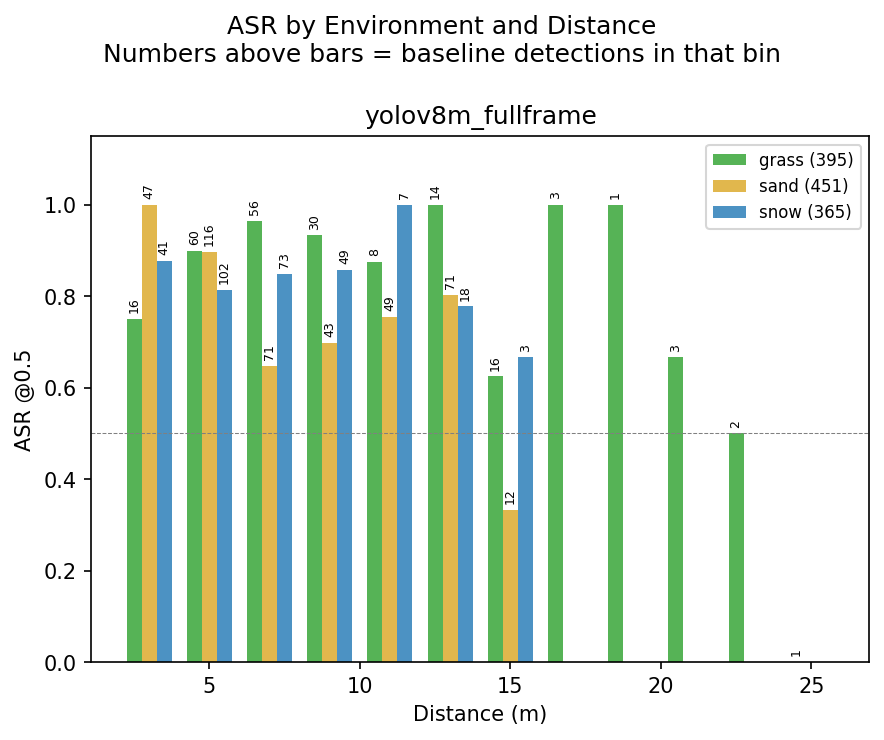}
    \caption{Breakdown of ASR Across Different Terrains and Distances. There are few baseline detections beyond 15 meters, so ASR becomes noisy.}
    \label{fig:envdistbreak}
\end{figure}

Furthermore, as shown in Figure~\ref{fig:envdistbreak}, the attack works on all three backgrounds, with 88.6\% ASR on grass, 84.6\% ASR on snow, and 79.7\% ASR on sand, with the caveat that after 15 meters, baseline detection begins to break down and results become noisy. To our knowledge, this is the first evaluation of clothing patch attacks on different natural terrains, as opposed to variations in weather or lighting~\cite{du2022physical,xi2025uradv}.

Sand is the hardest of the three environments, especially at distance, despite being up-weighted during training, because of the uniformity of the background. Against the smooth sand background, the person's outline is more pronounced than against the flecked grass or snow with footprints. 

\subsection{Attacking SAHI}

When trained against a YOLOv8m ensemble including a full-frame configuration and a SAHI configuration with 960-pixel tiles at 30\% overlap (a substantially stronger detector that recovers the subject in 98.8\% of frames compared to 75.3\% for full-frame inference), the differentiable SAHI loss $\mathcal{L}_\text{SAHI}$ allows UnaWear to achieve a suppression of 38.6\% of baseline detections. Effectiveness grows with distance, from 31--33\% within 8 meters to 43--51\% past it, which is where SAHI is more likely to be used. This comes at little cost to full-frame performance, as the ensemble patterns retain a full-frame ASR of 79.7\%.

\subsection{Pixels as a Metric}
\label{sec:pam}

The previous sections report results by range and elevation, but both have limitations. They depend heavily on each other and on the positioning of the human. For example, a person 10 meters away captured by a camera that is looking directly down from overhead occupies a fraction of the pixels of the same person viewed horizontally at that distance. This is compounded by the fact that different studies use different cameras with  different specifications, making any comparisons difficult. We therefore argue that using the number or fraction of attacker-controlled pixels as the fundamental quantity on which to base metrics would provide more effective insight and comparisons with related work. 

We define the number of adversarially controlled pixels in frame $i$ as $p_i = |M^{h}_i| + |M^{s}_i|$, where $|M_i^h|$ and $|M_i^s|$ are the number of pixels in hat and sweater masks in frame $i$, respectively. If we consider this on our 4K frames, note that YOLOv8 downsamples each frame by $6\times$ per side before inference, so the detector receives $\approx p_i/36$ attacked pixels. The count accounts for range, elevation, cropping, and camera optics all in a single quantity.

\begin{figure}
    \centering
    \includegraphics[width=.9\linewidth]{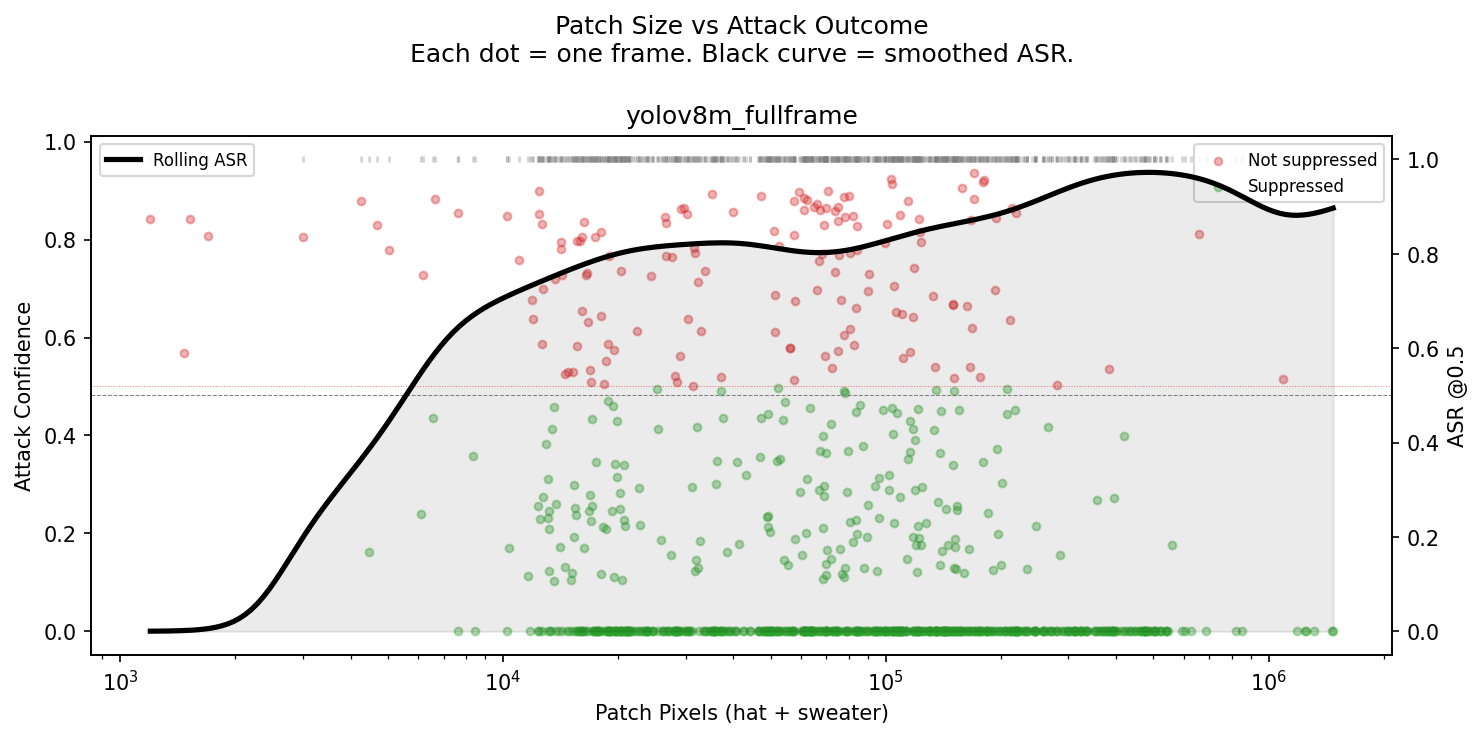}
    \caption{ASR vs.~Adversarially Controlled Pixels}
    \label{fig:pixles}
\end{figure}

Figure~\ref{fig:pixles} plots ASR of our UnaWear pipeline against $p$, smoothed with a Gaussian-weighted rolling average in log-space. ASR rises steeply with $p$ and levels off around $100 \times 100$ pixels on the 4K frame (so $17 \times 17$ when seen by the detector). This implies that as long as we can control this number of pixels, regardless of range, elevation, or camera optics, we can perform a successful patch attack on this detector. 

\subsection{Graybox Results and Transferability}
\label{sec:grayres}

Table~\ref{tab:gray} shows the results from training against an ensemble of five models: YOLOv8s, YOLOv8m, YOLOv8l, YOLOv5m, and YOLOv5l. Two additional more sophisticated models, YOLOv8x and YOLOv9c, were held out of training for evaluation. 

Contrary to our initial hypothesis, training against the ensemble resulted in a higher ASR against YOLOv8m (85.9\%) compared to training only against it (83.3\% ASR). This contradicts the assumption that training in a whitebox setting is the best way to attack a specific detector. Instead, the diversity of the training ensemble reduced overfitting effects and produced more robust adversarial patterns. This is consistent with Huang et al.'s~\cite{huang2023t} finding that self-ensembles improve performance. 

Our patterns also transferred to YOLOv8x and YOLOv9c with ASRs of 82.5\% and 84.6\%, respectively. This suggests that UnaWear is a promising foundation for further research in blackbox settings, since the pipeline may be effective even if we do not know exactly what detectors we are attacking, and because more sophisticated detectors can be compromised by training against weaker surrogates. 

\begin{table}[t]
\centering
\caption{Graybox results, full-frame}
\label{tab:gray}
\begin{tabular}{lcccc}
\toprule
Detector & Baseline det. & Det.\ rate & ASR@0.5 & ASR@0.3 \\
\midrule
YOLOv8s & 798 & 65.9\% & 79.7\% & 69.3\% \\
YOLOv8m & 912 & 75.3\% & 85.9\% & 78.8\% \\
YOLOv8l & 859 & 70.9\% & 84.7\% & 78.3\% \\
YOLOv5m & 796 & 65.7\% & 88.2\% & 83.4\% \\
YOLOv5l & 839 & 69.3\% & 90.3\% & 84.5\% \\
\midrule
YOLOv8x$^{\dagger}$ & 844 & 69.7\% & 82.5\% & 74.4\% \\
YOLOv9c$^{\dagger}$ & 916 & 75.6\% & 84.6\% & 77.5\% \\
\midrule
YOLOv8m (from \ref{sec:res-range}) & 912 & 75.3\% & 83.3\% & 76.2\% \\
\bottomrule
\end{tabular}

\vspace{2pt}
{\footnotesize $^{\dagger}$Transfer}
\end{table}

\section{Discussion}

\subsection{Implications for Wearable Patch Attacks and AML}

Our adversarial patterns successfully evade YOLO-based person detectors at distances of up to 18 meters and at elevations from $50^\circ$ to $90^\circ$. Depending on the optics and zoom settings of the overhead camera (Section~\ref{sec:pam}), effective attacks at further distances can also be achieved. Furthermore, our pipeline is specifically designed so the patches are easily manufactured with standard household printers. This provides further evidence that patch attacks represent a viable and increasingly relevant focus for privacy against AI computer vision tools.

On a broader scale, our results show that in adversarial machine learning for aerial computer vision, certain levers make more of a difference than others. First, steeper angles aid the patch attack, as they maximize the number of adversarial pixels (e.g., on an adversarial hat) while minimizing the silhouette of the person. This is why ASR is consistently high above $60^\circ$, but falls below $50^\circ$ (Figure~\ref{fig:ang_heat}). Adding adversarial pants to the experiment would certainly help close this gap. Second, the choice of detector model makes little difference. Patterns trained on weak YOLO models can easily be transferred to stronger models held out of training, so swapping or upgrading will likely not prevent this class of attack. That said, the inference pipeline does have an impact. SAHI was capable of detecting the person in 98.8\% of frames, and while our attacks were successful, they only suppressed detection in 38.6\% of those frames, as the pattern had to defeat every tile rather than just one, giving the detector many more chances. This redundancy is thus a cheap, model-agnostic mechanism which can help reduce patch success, but never eliminate it. On the flip side, patches evaluated with only full-frame inference may overestimate the threat they pose to deployed systems.  

\subsection{Limitations and Future Work}
\label{sec:disc-fw}
This paper focuses on the theory and method of the UnaWear pipeline, providing a foundation for future work.
A human-subjects study testing adversarial clothing on a diversity of people, ablation experiments, and further comparisons against prior work using adversarially controlled pixels as a metric are the most immediate next steps.

Additionally, expanding UnaWear to the blackbox setting and incorporating non-YOLO models in the ensemble would provide additional robustness. However, we note that most documented drone systems in industry and academic use YOLO models~\cite{song2024ednet,suo20233}, so while the inclusion of additional model families would be interesting, their omission does not prevent UnaWear from being practically applicable. Finally, investigating wearer-induced deformation, illumination matching, and the decoupled generator of Zhu et al.~\cite{zhu2026rfa} are also promising directions for future work.

\subsection{Ethical Considerations}

This work is focused on evading aerial automated person detection systems. It is important to note the extreme cost asymmetry between adversarial patch attacks and other techniques used to defeat these systems, such as electromagnetic or kinetic disruption. As with most AML technologies, UnaWear could be used for ethical or unethical purposes. Although our motivation is the former, it is important to acknowledge the latter. The moral and legal use of adversarial garments depends on the circumstances and applicable laws. How automated recognition and AI interact with these laws is an important question for legal and humanitarian authorities. We publish our findings consistent with the existing literature investigating wearable patch attacks in order to illustrate a vulnerability in deployed technology.

\section{Conclusion}

We present UnaWear, a pipeline for producing printable patterns for clothes such as hats and sweaters that evade aerial person detection systems. Our central contribution is improving realism during training by applying candidate patterns to chroma-keyed garments in real video frames, retaining environmental factors such as blur, illumination, lighting, and positioning of the person. We incorporate this into a unified machine learning pipeline containing an augmentation stack and printability considerations, and novel SAHI considerations to maximize attack success.

Our results show effectiveness at different elevations, azimuths, and distances, as well as transferability to more sophisticated models. We also present, to our knowledge, the first attack against SAHI in the AML setting.

As AI-based person detection is increasingly deployed, our work shows that this class of physical attack no longer represents simply an intriguing lab experiment, but a  practical concern that necessitates further research on attacks, defenses, and legal/ethical implications.

\begin{credits}
\subsubsection{\ackname} We would like to thank Forrest Davis for his feedback on the project. We would also like to thank the Colgate University Department of Computer Science, Anne Perring with the Colgate Alumni Memorial Scholars Program, Patrick Taylor with the Colgate Film and Media Studies Department, Joe Eakin with the Ho Tung Visualization Laboratory, Ahmad Khazaee with the Creative Technologies Department, and the Hamilton Public Library. Finally, we would like to thank Tolga Dincer and Kyriakos Tsoukalas for their support with High Performance Computing (HPC) resources on the Colgate Supercomputer~\cite{colgate_supercomputer}.

Anthropic's Claude (\href{https://claude.ai}{claude.ai}) was used to assist with the creation and debugging of several parts of our codebase. In all cases, the LLM was prompted with specific goals, and the outputs were manually verified by the authors. 
To promote transparency, all instances of AI-generated code are clearly marked with comments. 
Furthermore, Claude was used to proofread the paper and aid in the formatting of Table~\ref{tab:rw-comp}. We assume full responsibility for the accuracy of the AI-generated content.

\subsubsection{\discintname} The authors declare no potential conflicts of interest.
\end{credits}

\bibliographystyle{splncs04}
\bibliography{main}

\end{document}